%% file: main.tex
\documentclass[10pt,twocolumn,letterpaper]{article}

\usepackage[pagenumbers]{cvpr}

\input{preamble}

\definecolor{cvprblue}{rgb}{0.21,0.49,0.74}
\usepackage[pagebackref,breaklinks,colorlinks,allcolors=cvprblue]{hyperref}

\hypersetup{
  pdftitle={WeaveVLA: Should Long-Horizon Robot Policies Keep Their Weights Fixed?},
  pdfauthor={Guodong Du and Wanyu Lin}
}

\title{WeaveVLA: Should Long-Horizon Robot Policies\\
Keep Their Weights Fixed?}
\author{Guodong Du \qquad Wanyu Lin\thanks{Corresponding author.}\\
Department of Computing, The Hong Kong Polytechnic University\\
{\small\ttfamily guodong.du@connect.polyu.hk \quad wan-yu.lin@polyu.edu.hk}}
\date{}

\begin{document}
\maketitle
\input{sec/0_abstract}
\input{sec/1_intro}
\input{sec/2_related_work}
\input{sec/3_backg_motivation}
\input{sec/4_method}
\input{sec/5_experiments}
\input{sec/6_analysis}
\input{sec/7_conclusion}
\clearpage
\input{sec/9_llm_usage}

{
\small
\bibliographystyle{ieeenat_fullname}
\bibliography{main}
}

\end{document}

%% file: preamble.tex
\usepackage[utf8]{inputenc}
\usepackage[T1]{fontenc}
\usepackage{multirow,tabularx}
\usepackage{colortbl,pifont}
\usepackage{microtype}
\usepackage{placeins}
\usepackage{needspace}
\graphicspath{{figs/}}

\DeclareRobustCommand{\venue}[1]{\textsuperscript{\textcolor{gray}{\scriptsize[#1]}}}

\definecolor{TableHeader}{HTML}{EAE9E8}
\definecolor{TableFocus}{HTML}{F8EEE8}
\definecolor{TableGroup}{HTML}{3E5680}
\definecolor{TableResult}{HTML}{764322}
\definecolor{TableGain}{HTML}{286450}
\definecolor{TableDrop}{HTML}{893645}
\newcommand{\paperrowcolor}[1]{\rowcolor{#1}[\dimexpr\tabcolsep-\arrayrulewidth\relax][\tabcolsep]}
\newcommand{\tableheadrow}{\paperrowcolor{TableHeader}}
\newcommand{\tablefocusrow}{\paperrowcolor{TableFocus}}
\newcommand{\tablegroup}[1]{\textcolor{TableGroup}{#1}}
\newcommand{\tableresult}[1]{\textcolor{TableResult}{#1}}
\newcommand{\tablegain}[1]{\textcolor{TableGain}{#1}}
\newcommand{\tabledrop}[1]{\textcolor{TableDrop}{#1}}

%% file: sec/0_abstract.tex
\begin{abstract}
In long-horizon household manipulation, geometry and contact conditions
change even when the skill instruction stays the same. We ask whether
adapting weights to the current context improves control over shared
static adapters. \textbf{WeaveVLA} fuses the skill instruction, camera
images, and robot state before the vision--language Transformer. Two
hypernetworks use this shared context to generate the LoRA parameters for
the vision--language and action modules of a frozen backbone. We train the
hypernetworks through action supervision. Each action query refreshes these
parameters once, and all sampling steps for its action chunk reuse them. We compare shared static
adapters, skill-entry generation, and per-query generation with live
observations and the same action-query schedule. On 50 planner-guided
BEHAVIOR-1K activities, WeaveVLA achieves the highest mean full-task
success and partial goal completion on each of three VLA backbones.
With QwenPI\_v3, it reaches 34.5\% full-task success, 3.1 percentage
points above adapted \mbox{NestedVLA} and 4.7 points above shared LoRA.
Its partial goal completion score is 56.8 out of 100, a gain of 3.0 points
over the strongest baseline on this backbone.
\end{abstract}

%% file: sec/1_intro.tex
\section{Introduction}
\label{sec:intro}

Long-horizon robot tasks often require a sequence of skills, each of which can involve changing control conditions. To make microwave popcorn, for example, the planner must sequence skills such as opening the microwave door, picking up the bag, placing it inside, closing the door, and starting the microwave. During the skill ``Place the bag in the microwave,'' the robot brings the bag near the opening, adjusts its orientation, and slides it inside (Figure~\ref{fig:motivation_hierarchy_v8}). One skill instruction spans these changes in geometry and contact.

Recent vision-language-action (VLA) work on long-horizon manipulation studies both skill composition and progress within a subtask. AtomicVLA~\citep{zhang2026atomicvla} plans a sequence of atomic skills and combines a shared action expert with a specialist selected for the current skill. PALM~\citep{liu2026palm} anticipates the next interaction to predict actions and estimate progress within the current subtask.

\input{figs/6_motivation_polished_v17}
\input{tabs/related_work}

LoRA~\citep{hu2021lora} offers a parameter-efficient way to adapt pretrained VLA models such as OpenVLA~\citep{kim2024openvla} or $\pi_0$~\citep{black2024pi0} to downstream tasks. In a long-horizon task, shared static LoRA lets a policy respond to the current skill instruction, images, and robot state with the same adapter weights across the skill sequence.
Generating an adapter at skill entry can specialize the weights to the initial
scene and goal. Later, the same instruction may still be active when the robot
reaches the opening and begins insertion. Refreshing the adapter within the
skill lets its weights respond to these changes. Does this improve execution
when the policy already sees the current inputs?

PhaseLoRA~\citep{guo2026phaselora} responds to changes in control
regime by combining learned low-rank bases in the action expert.
HY-WU~\citep{team2026hywu} directly generates low-rank factors from
the source image and instruction for an edit. We introduce \textbf{WeaveVLA} to study parameter generation during
planner-guided execution of multi-skill household tasks. The planner
issues the current skill instruction as the activity progresses.
Within that skill, two hypernetworks use a fused representation of
the instruction, current camera images, and robot state to directly
generate both LoRA factors for selected layers of the VLM and action
model. The factors define additive updates to the frozen base weights.

Action supervision trains the conditioning modules and hypernetworks. Prompts come from dataset annotations during training and from the planner at deployment. The hypernetworks use input features to generate factors before the VLM Transformer, which runs once per action query.

On 50 household activities from BEHAVIOR-1K~\citep{li2024behavior1k},
we compare WeaveVLA with each frozen base, shared static LoRA, and
adaptations of PhaseLoRA~\citep{guo2026phaselora} and
NestedVLA~\citep{nestedvla2026} under a shared execution protocol.
WeaveVLA achieves 34.5\%, 33.9\%, and 32.4\% full-task success on
QwenPI\_v3, $\pi_{0.5}$, and GR00T N1.7, respectively
(Table~\ref{tab:current_results}). These scores exceed adapted
NestedVLA, the strongest baseline on all three backbones, by
3.1, 2.9, and 2.7 percentage points, respectively.
Within a skill, we separately measure action loss after a phase-specific
update, phase completion by specialist adapters, and full-skill success
(Figure~\ref{fig:motivation_tests}). The paired placement trials favor phase-matched context replay. The
per-query versus skill-entry interval spans zero.

We make three \textbf{contributions}.

\begin{itemize}
\setlength{\itemsep}{2pt}
\setlength{\parskip}{0pt}
\item \textbf{Adapter behavior across phases.} We test how a training step
on one phase affects the others and compare phase-specific adapters on
the same starting states.
\item \textbf{Planner-conditioned weight generation.} \textbf{WeaveVLA} generates
both LoRA factors for the vision--language and action modules from the
current skill instruction, images, and robot state.
\item \textbf{Matched long-horizon evaluation.} We compare adaptation
methods on 50 BEHAVIOR-1K activities across three backbones and use paired
placement trials to test refresh schedules and context alignment.
\end{itemize}

%% file: figs/6_motivation_polished_v17.tex
\begin{figure*}[t]
  \centering
  \includegraphics[width=\textwidth]{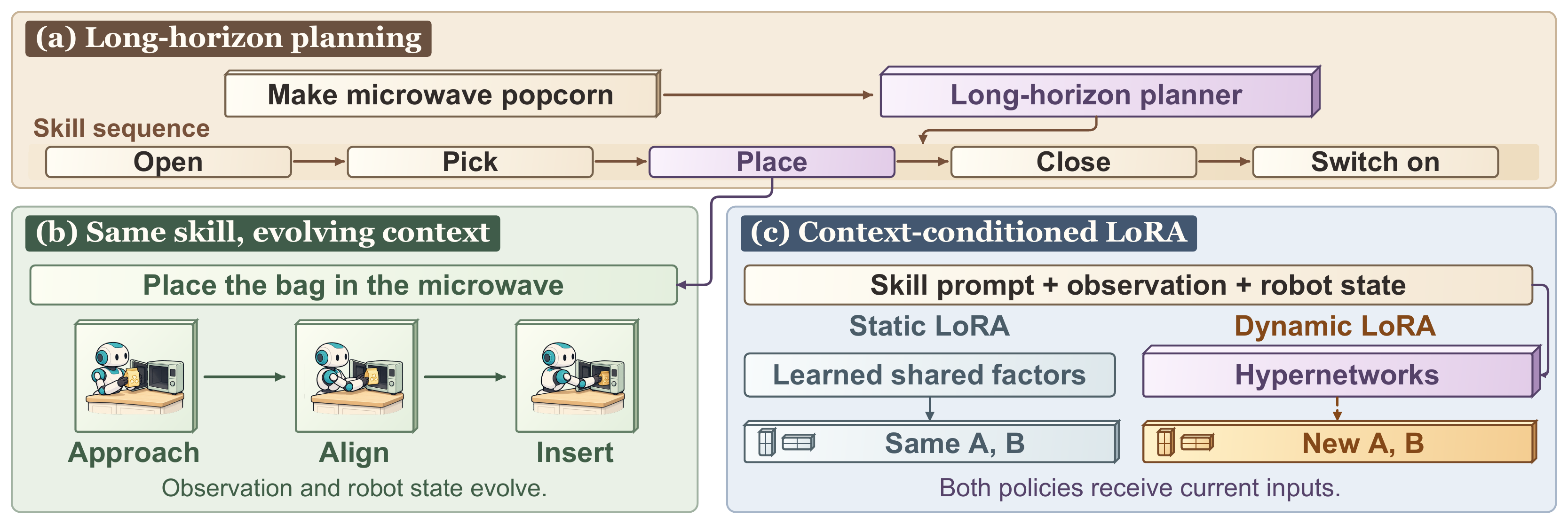}
  \caption{\textbf{From long-horizon planning to adaptation within a skill.}
  \textbf{(a)} The planner turns a task goal into a skill sequence.
  \textbf{(b)} In the illustrated placement skill, one instruction spans
  approach, alignment, and insertion as the observation and robot state change.
  \textbf{(c)} Both policies receive the same current inputs. Static LoRA keeps
  its learned factors fixed. With dynamic LoRA, the hypernetworks
  generate new factors $A,B$ at each action query.}
  \label{fig:motivation_hierarchy_v8}
\end{figure*}

%% file: tabs/related_work.tex
\begin{table*}[!t]
\centering
\small
\setlength{\tabcolsep}{3pt}
\renewcommand{\arraystretch}{1.13}
\caption{\textbf{How methods adapt model weights.}
Each action query predicts one action chunk. A checkmark indicates that
effective weights can change within a skill, and \textemdash{} denotes a
non-robot application.}
\label{tab:related_interfaces}
\begin{tabularx}{\textwidth}{l|c|c|>{\centering\arraybackslash}X|c|c}
\toprule
\tableheadrow
Method & Domain & Conditioning inputs & Adaptation & Granularity & Within skill \\
\midrule
Shared LoRA\venue{ICLR'22}~\citep{hu2021lora} & General & \textemdash & Keep $A$ and $B$ fixed & Fixed & \ding{55} \\
DnD\venue{NeurIPS'25}~\citep{liang2025dnd} & LLM/VLM & Task prompt & Generate $A$ and $B$ & Task & \textemdash \\
NestedVLA\venue{NeurIPS'26}~\citep{nestedvla2026} & Robot & Task ID & Generate/retrieve $\Delta W$ & Task & \ding{55} \\
HY-WU\venue{arXiv'26}~\citep{team2026hywu} & Editing & Image, edit instruction & Generate $A$ and $B$ & Edit & \textemdash \\
MAST-VLA\venue{CoRL'26}~\citep{yang2026mastvla} & Robot & Skill type, token features & Mix LoRA experts & Token & \ding{51} \\
PhaseLoRA\venue{NeurIPS'26}~\citep{guo2026phaselora} & Robot & VLM features, action history & Combine $B$ bases & Action query & \ding{51} \\
\midrule
\tablefocusrow
\textbf{WeaveVLA (ours)} & Robot & Images, robot state, \textbf{\tableresult{skill instruction}} & Generate $A$ and $B$ & Action query & \ding{51} \\
\bottomrule
\end{tabularx}
\end{table*}

%% file: sec/2_related_work.tex
\section{Related work}
\label{sec:related}

\input{figs/9_motivation_tests_v18}

\paragraph{Long-horizon manipulation.}
RoboCasa365~\citep{nasiriany2026robocasa365} benchmarks household
manipulation across kitchen layouts, and RoboCerebra~\citep{han2025robocerebra}
evaluates reasoning over long skill sequences.
Hi Robot~\citep{shi2025hirobot} translates user instructions and feedback
into skill commands. AtomicVLA~\citep{zhang2026atomicvla} composes atomic
skills, and PALM~\citep{liu2026palm} tracks subtask progress.
Hu et al.~\citep{hu2026orchestrating} compare planners, controllers, and skill switching within the same hierarchy.
CoT-VLA~\citep{zhao2025cotvla} predicts future images as visual subgoals,
while Action-Sketcher~\citep{tan2026actionsketcher} represents plans as visual
sketches. Fast-ThinkAct~\citep{huang2026fastthinkact} uses latent plans.
RoboMME~\citep{dai2026robomme} and RoboMemArena~\citep{lei2026robomemarena}
evaluate history-dependent manipulation, including counting actions and
handling occlusion. MemoryVLA~\citep{shi2026memoryvla} retrieves perceptual
and semantic features from past observations.
TRM-VLA~\citep{li2026trmvla}, HiF-VLA~\citep{lin2026hifvla},
AVA-VLA~\citep{xiao2026avavla}, and OptimusVLA~\citep{li2026optimusvla}
use reasoning traces, motion features, recurrent attention, and retrieved
action priors, respectively.
On BEHAVIOR-1K, Larchenko et al.~\citep{larchenko2026onepolicy} condition
one VLA on task and stage embeddings. IF1001~\citep{he2026wam} switches
among trained adapters.

\paragraph{Parameter generation.}
A HyperNetwork~\citep{ha2016hypernetworks} maps features to weights. Hyper-LoRA~\citep{xiong2024robotichyperlora} uses task language
and layer indices to generate Octo LoRA factors for domain adaptation.
DnD~\citep{liang2025dnd} trains on prompt--checkpoint pairs to generate
adapters for new tasks. LoRAGen~\citep{huang2026loragen} uses latent
diffusion with supervision on effective adaptation matrices and a
module-aware decoder. TFlow~\citep{bao2026tflow} generates receiver-model
LoRA factors from sender hidden states and informs our factor decoder.
HY-WU~\citep{team2026hywu} generates LoRA from an image and editing
instruction. On WU-Eval, full
generation scores 4.02, shared LoRA 3.98, averaged parameters 3.92, and
shuffled conditions 3.93.
These controls motivate our context-matching test.

\Needspace{5\baselineskip}
\paragraph{VLA weight adaptation.}
Table~\ref{tab:related_interfaces} compares when and how adapters change.
Shared LoRA~\citep{hu2021lora} keeps a single adapter fixed throughout
execution. NestedVLA~\citep{nestedvla2026} generates an action-side
residual and retrieves a stored VLM residual for the selected task.
During execution, SWAP~\citep{das2026swap} selects a full policy
per action chunk, while MAST-VLA~\citep{yang2026mastvla} routes learned
LoRA experts per token. PhaseLoRA~\citep{guo2026phaselora} combines
learned action-side $B$ bases at each query and holds $A$ fixed.
MorphAct~\citep{liu2026morphact} conditions action-side generation on
features from the adapted VLM.
GenVLA~\citep{hu2026genvla} generates both adapters from frozen VLM features
and recent state--action history, then re-encodes the input with the
adapted VLM. WeaveVLA conditions generation before the VLM Transformer
on the planner's skill instruction, current images, and robot state.
We compare generation at skill entry with refresh within the same skill.

%% file: figs/9_motivation_tests_v18.tex
\begin{figure*}[t]
\centering
\includegraphics[width=\textwidth]{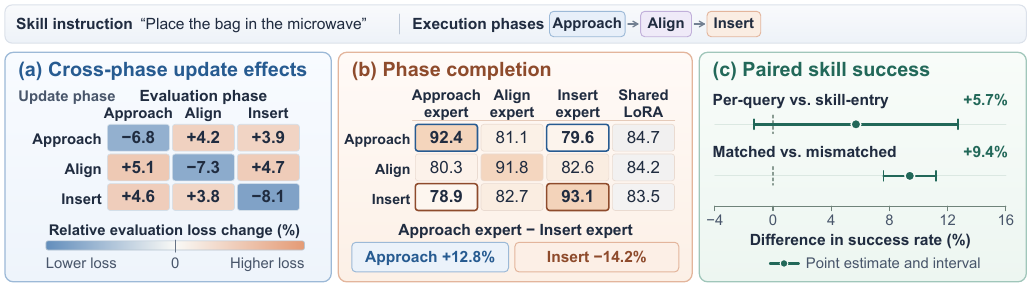}
\caption{\textbf{Tests of adaptation within a skill.}
\textbf{(a)} Relative change in evaluation loss (\%) after one optimizer
step per row, starting from the same shared-LoRA checkpoint and optimizer
state. Each column reuses its evaluation batch before and after the step.
The update uses a separate batch. \textbf{(b)} Phase completion rates (\%) for rank-$r$
adapters on the same restored states. The outlined cells compare the
Approach and Insert experts on both phases. \textbf{(c)} Full-skill success
contrasts for two separately trained deployment strategies and for replay
at a fixed checkpoint. Each uses 900 rollout pairs matched by starting
state. Bars show paired 95\% bootstrap intervals clustered by starting
state. Differences in (b) and (c) are in percentage points.}
\label{fig:motivation_tests}
\end{figure*}

%% file: sec/3_backg_motivation.tex
\section{Motivation: Adapting during execution}
\label{sec:background}

\definecolor{motivationfocus}{HTML}{AA2C63}
\noindent\textcolor{motivationfocus}{\textbf{Should adapter weights stay fixed within a skill?}}

A planner specifies a skill's goal, but the physical demands change
during execution. A robot can make broad corrections during approach,
while even a small orientation error can obstruct insertion.
Figure~\ref{fig:motivation_hierarchy_v8}(b) shows how one instruction spans
these phases. The timing of phase changes can vary between rollouts.

\Needspace{3\baselineskip}
Generating LoRA factors at skill entry lets the policy specialize to the
current goal. Generating them at each action query also lets the policy
respond to changes in geometry and contact within that skill. A policy with
shared LoRA already receives the current skill instruction, images, and
robot state. Long-VLA~\citep{fan2025longvla} uses different visual token masks
for movement and interaction. Phase-conditioned policy
optimization~\citep{manni2026multiphase} also uses phase information to
condition a single policy.
Figure~\ref{fig:motivation_tests} separates three questions:
whether phases compete in the training objective, whether they favor
different weights during control, and whether changing weights helps
complete a skill.

\input{figs/5_weavevla_architecture}

\paragraph{Phases within a skill.}
Figure~\ref{fig:motivation_tests} follows one instruction, \emph{Place the
bag in the microwave}. Approach brings the held bag toward the opening.
Alignment corrects its lateral position and orientation near the opening.
Insertion advances the bag inside. These phase names index the diagnostic
comparisons. WeaveVLA's generator receives the active skill instruction,
current images, and robot state.

\paragraph{\textcolor{motivationfocus}{Can improving one phase hurt another?}}
In Figure~\ref{fig:motivation_tests}(a), a row names the phase used for
one optimizer step and a column names the phase used for evaluation.
Each row begins with the same shared-LoRA weights and optimizer state.
For every column, we measure the action loss before and after the step
on the same independent evaluation batch. The cells report
$100(L_{\mathrm{after}}-L_{\mathrm{before}})/L_{\mathrm{before}}$.
Each of the three updates lowers loss on its own phase and raises
loss on the other two, revealing a local trade-off.

\paragraph{\textcolor{motivationfocus}{Which weights work best in each phase?}}
In Figure~\ref{fig:motivation_tests}(b), each column corresponds to a
rank-$r$ adapter. A phase expert trains on its own phase. The shared LoRA
of the same rank trains on all phases. Within a row, every adapter starts
from the same restored states and receives the same skill instruction.
Phase completion scores reaching that phase's local end condition.
The highlighted cells compare the same two experts in two different
phases. The approach expert leads the insertion expert by 12.8 percentage
points during approach, then trails it by 14.2 points during insertion.
The ranking reversal shows that the two adapters have
complementary strengths on these local phase tests.

\paragraph{\textcolor{motivationfocus}{Does refreshing help complete the skill?}}
An action query predicts the next action chunk. A refresh regenerates the
LoRA factors before that prediction. In the first comparison in
Figure~\ref{fig:motivation_tests}(c), per-query generation refreshes at
every query. Skill-entry generation refreshes at the first query and reuses
those factors until the next skill. We train each policy for its deployment schedule. Both receive current
policy inputs on every query. The per-query strategy has a 5.7-point
higher full-skill success rate, with a paired 95\% interval of
$[-1.3,12.7]$ percentage points, which spans zero.

In the second comparison, the generator gets a synchronized image and
robot state from another rollout of the same skill. Matched replay uses
a donor frame from the current phase, while mismatched replay uses a frame
from a different phase. Both arms keep the checkpoint, skill instruction,
query schedule, and live policy inputs fixed. Full-skill success is
9.4 percentage points higher with matched replay. The 95\% confidence
interval spans gains of 7.6 to 11.2 points.
Each comparison uses 900 rollout pairs matched by starting state.
The bootstrap resamples starting states, preserving pairs and
conditioning on the evaluated checkpoints.

%% file: figs/5_weavevla_architecture.tex
\begin{figure*}[t]
  \centering
  \includegraphics[width=\textwidth]{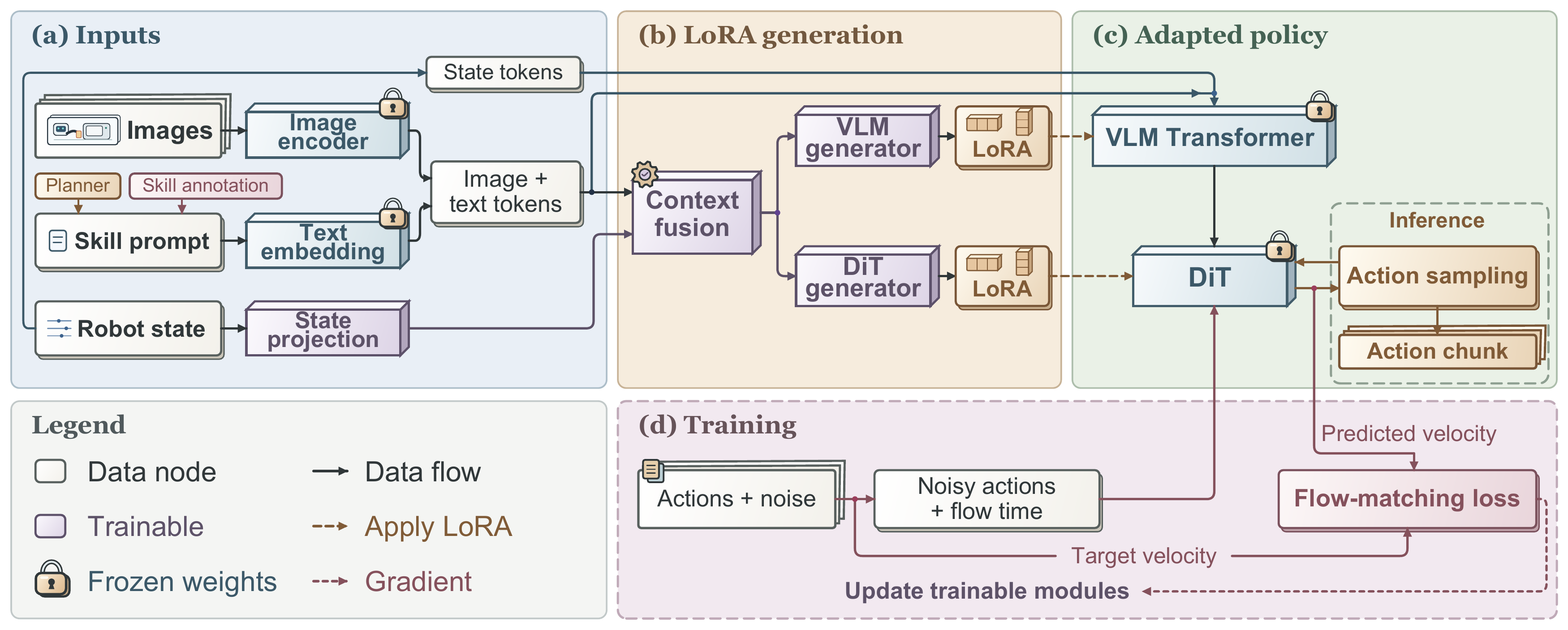}
  \caption{\textbf{WeaveVLA architecture and training.}
  \textbf{(a) Inputs.} The skill prompt comes from the planner at inference and
  from dataset annotations during training. Native state tokens enter the VLM.
  \textbf{(b) LoRA generation.} The VLM and DiT each have a hypernetwork
  that takes the fused features and generates both LoRA factors $A,B$ for each target layer.
  \textbf{(c) Adapted policy.} The policy uses one VLM Transformer
  forward pass per action query. Action sampling reuses the generated factors
  across the steps that produce a chunk.
  \textbf{(d) Training.} Flow matching compares the DiT's predicted velocity
  with the target velocity. Gradients pass through the frozen policy and
  generated factors to update the trainable modules.}
  \label{fig:weavevla_architecture}
\end{figure*}

%% file: sec/4_method.tex
\section{Conditional parameter generation}
\label{sec:method}

At each action query, WeaveVLA generates LoRA factors from the current
skill instruction, camera images, and robot state. The instruction specifies
the goal. The images and robot state describe the conditions under which it
must be achieved. The frozen vision--language model (VLM) and the
backbone's action model each have an independent hypernetwork. Both use
the shared context to generate LoRA factors for their respective target
layers. Figure~\ref{fig:weavevla_architecture}(a,b) shows the variant with a diffusion Transformer (DiT).

\paragraph{Inputs to the hypernetworks.}
The planner supplies the skill instruction at deployment and can use history
to choose it. During training, we use the corresponding skill annotation from
the dataset.

The frozen VLM image encoder and text embedding layer produce image and text
tokens. A trainable projection maps the measured robot state. A trainable
fusion module combines these inputs into a shared condition $c_t$ for
both hypernetworks. During placement, the instruction stays the same
from approach to insertion. The new images and robot measurements
change $c_t$ as the bag moves.

\paragraph{Generating both low-rank factors.}
Shared LoRA~\citep{hu2021lora} learns two factors per target layer and keeps
them fixed during execution. In WeaveVLA, the corresponding hypernetwork
generates both factors from the shared context. For a target layer with frozen
weights $W$, the generated factors $A_t$ and $B_t$ give the weights used at
action query $t$:
\begin{equation}
 W_t=W+\frac{\alpha}{r}B_tA_t.
 \label{eq:cpg}
\end{equation}
Here $r$ is the LoRA rank and $\alpha/r$ is the standard LoRA scaling.
For a layer with $d_{\mathrm{in}}$ inputs and $d_{\mathrm{out}}$ outputs,
the hypernetwork uses separate output projections to produce
$A_t\in\mathbb{R}^{r\times d_{\mathrm{in}}}$ and
$B_t\in\mathbb{R}^{d_{\mathrm{out}}\times r}$. This emits
$r(d_{\mathrm{in}}+d_{\mathrm{out}})$ values for that layer and query.
The trainable parameters are the state projection, fusion module, and
hypernetwork weights.

For an input feature $x$, the adapted layer outputs
$Wx+(alpha/r)B_t(A_tx)$. The generated correction acts through the
rank-$r$ intermediate $A_tx$. Because the hypernetwork computes the
factors from $c_t$, the correction can change across queries even when
the layer receives the same $x$.

\paragraph{Action prediction and parameter refresh.}
Both hypernetworks read $c_t$ directly. Each generates the factors for its
own module before the VLM Transformer runs. The Transformer processes
the same live image and instruction tokens once per query with the VLM
factors applied. The action model then uses the resulting VLM features
and its own factors to predict the next action chunk.

A \emph{refresh} is a new forward pass through the hypernetworks. In a
flow-based action model, all velocity evaluations used to sample one chunk
reuse the same factors. The next action query uses a fresh observation
and robot state for action prediction. When refreshing less often, the
policy reuses the most recent factors until the next scheduled refresh.
This separates the parameter refresh schedule from the action-query schedule.

\paragraph{Action-supervised training.}
We use demonstrated actions to train the state projection, the
fusion module, and both hypernetworks (Figure~\ref{fig:weavevla_architecture}(d)).
The base weights of both policy modules stay frozen.

With a flow-matching action model, we mix a demonstrated action chunk
$a^\star$ with Gaussian noise $\epsilon$ at flow time $u\in[0,1]$.
The policy uses the current context and the adapted weights in
Eq.~\eqref{eq:cpg} to predict a velocity $\hat v$ from the mixture $x_u$ and
flow time $u$. The loss compares this prediction with the target velocity
$a^\star-\epsilon$:
\begin{equation}
 \begin{aligned}
 x_u&=(1-u)\epsilon+u a^\star,\\
 \mathcal L_{\mathrm{FM}}
 &=\mathbb E\!\left[\left\|\hat v-(a^\star-\epsilon)\right\|_2^2\right].
 \end{aligned}
 \label{eq:training}
\end{equation}
We average the loss over valid action dimensions and time steps in the chunk.
Gradients pass through the policy and the generated factors to the trainable
modules.

\paragraph{Initialization and matched controls.}
At initialization, the hypernetworks output zero for $B$ and nonzero values
for $A$. Their product is zero, so the policy starts with the base weights.
We initialize each output projection based on its input dimension.

The shared static LoRA control starts from the same base checkpoints and uses
the same target layers, rank $r$, and scale $\alpha/r$. It also uses the same
training data, skill text, robot state, and action loss. The
constant-condition control feeds a zero vector to the same hypernetwork
architecture at training and inference. This holds generator capacity fixed
when testing the value of the conditioning inputs.
\FloatBarrier

%% file: sec/5_experiments.tex
\section{Experiments}
\label{sec:experiments}

The main comparison covers 50 BEHAVIOR-1K activities~\citep{li2023behavior1k,li2024behavior1k}.
Smaller BEHAVIOR-1K cohorts compare generator inputs and
refresh schedules under explicit checkpoint controls. RoboTwin~\citep{chen2025robotwin}
provides an adapter study. We also test memory-dependent tasks on a
physical robot.

\subsection{Evaluation setup}
\label{sec:eval_setup}

\paragraph{Training controls.}
We compare methods on QwenPI\_v3 from
StarVLA~\citep{community2026starvla}, $\pi_{0.5}$~\citep{black2025pi05},
and GR00T N1.7~\citep{nvidia2026gr00tn17}. The methods within
each comparison start from the same pretrained checkpoint and share the
demonstration split and checkpoint selection criterion. Within an
ablation, we keep the action-query schedule and LoRA scale fixed.

\paragraph{Rollout controls.}
Each policy predicts actions from current camera observations, the
planner's instruction for the active skill, and the robot state.
The BEHAVIOR-1K comparisons share the online planner, navigation
controller, evaluation starts, time limit, and query schedule. The same planner can issue different instructions as rollouts diverge.
We evaluate weight adaptation over complete activity rollouts.
Hammele et al.~\citep{hammele2026whatmatters} show that task success
depends on how many actions are executed per query.

\paragraph{Metrics and pairing.}
Full-task success (SR) is the fraction of rollouts that reach the goal.
Goal Q~\citep{li2024behavior1k} measures partial completion on a 0--100 scale.
Macro averages weight activities equally. Differences use the displayed
scales. For each adapted method, three training seeds each run once
from 20 common starts per activity, yielding 3,000 rollouts per method
and backbone across 50 activities. The unadapted policy uses the same
starts.

\Needspace{5\baselineskip}
\subsection{Full-task results on BEHAVIOR-1K}
\label{sec:core_comparisons}

\paragraph{No LoRA and shared static LoRA.}
No LoRA runs the shared pretrained checkpoint with its native action head
and no adapter on the evaluated embodiment. Shared LoRA~\citep{hu2021lora}
trains a single adapter with the action loss and holds its factors fixed
throughout each rollout.

\paragraph{PhaseLoRA~\citep{guo2026phaselora}.}
For the BEHAVIOR-1K adaptation, we derive auxiliary precision and event
labels from demonstrated end-effector motion and gripper changes. These
labels supervise a router trained alongside the action prediction loss.
At each query, the router reads current context and past executed actions
to predict two coefficients. They combine learned action-side $B$ bases
with a shared $A$. The VLM adapter is fixed during execution.

\paragraph{NestedVLA~\citep{nestedvla2026}.}
We train separate skill LoRAs on the training split, then train a generator
to reconstruct the corresponding weight residuals from the skill prompt.
At execution, the generator produces an adapter when the planner switches
skills and holds it for that skill.

\paragraph{Results.}
WeaveVLA has the highest mean SR and Goal Q on each backbone in
Table~\ref{tab:current_results}. On QwenPI\_v3, it reaches 34.5\% SR and
56.8 Goal Q, compared with 31.4\% SR and 53.8 Goal Q for adapted NestedVLA,
the strongest baseline. On $\pi_{0.5}$ and GR00T N1.7, its SR is 33.9\%
and 32.4\%, compared with NestedVLA's 31.0\% and 29.7\%. Compared with
shared LoRA, the SR gains on QwenPI\_v3 and $\pi_{0.5}$ are 4.7
and 5.3 percentage points, respectively.

\input{tabs/current_results_structure_v18}

\subsection{BEHAVIOR-1K and RoboTwin controls}
\label{sec:controlled_comparisons}

\paragraph{Adapter controls.}
We split skill-annotated demonstrations by parent episode. All four
variants predict actions from the current images, skill instruction, and
robot state. They use the same planner to execute the full task.

\paragraph{Four adapter variants.}
\textbf{Static} learns a shared adapter directly and reuses it throughout
the rollout. \textbf{Constant} uses the generator architecture with an
all-zero conditioning vector during training and inference.
\textbf{Entry} trains the generator on context from the first query of
each skill. At deployment it generates factors at that query and reuses
them for the rest of the skill. \textbf{Query} trains on the current context
and regenerates the factors at every deployment query.

Table~\ref{tab:five_activity_summary} covers Turn on radio, Pick up trash,
Move boxes, and Make popcorn. Query reaches 48.5\% macro SR and 56.4 Goal Q. Its macro SR exceeds Static,
Constant, and Entry by 5.5, 7.5, and 3.5 percentage points, respectively.
The largest SR gain over Static is 8.0 percentage points on Make popcorn.

\input{tabs/behavior_five_task_summary}

\paragraph{RoboTwin action adapters.}
\label{sec:historical_robotwin}
Table~\ref{tab:main_results} compares adapters from the earlier action-only
conditional parameter generator (CPG). Each uses the same frozen
75k-step base, with 40k adapter steps, $\alpha/r=2$, generator output scale
1, training seed 42, and evaluation seed 0. The fixed-condition arm
receives zeros. The current-context arm uses frozen VLM features.

Scaling the output projection for factor $A$ at initialization reduces its
weight standard deviation from $0.02$ to $0.02/\sqrt{256}$. Factor $B$
starts at zero in both cases. At rank 64, success increases from
59.2\% to 62.4\% with that change. At rank 16, the corresponding rates
are 60.5\% and 60.2\%.

\input{tabs/main_results}
\input{tabs/real_robot_results}

\paragraph{Warm-start residual study.}
An independent rank-64 RoboTwin comparison starts from a trained static
adapter. The starting adapter succeeds on 309 of 500 rollouts, joint
tuning of the adapter and residual generator succeeds on 313, and
training the generator alone succeeds on 311. Both residual variants use
40k additional steps with one training seed.

\subsection{Real-robot evaluation}
\label{sec:real_robot}

\input{tabs/core_ablations_structure_v18}

On an AgileX Cobot Mobile ALOHA bimanual robot, we evaluate five
memory-dependent RoboMemArena~\citep{lei2026robomemarena} tasks. Both methods use $\pi_{0.5}$ as the low-level VLA and
one checkpoint per method. Each task has 20 trial pairs with matched
reset conditions. We record full-task completion and the correctness
of the memory-dependent decision. A rollout that fails before the
decision receives zero decision credit. Table~\ref{tab:real_robot_results}
gives success counts by task. Across 100 trials per method, task successes total 55 for WeaveVLA and
50 for shared LoRA. Correct decisions total 69 and 64, respectively.

\begin{samepage}
WeaveVLA records more task successes and correct decisions on four of
the five tasks. The shell game accounts for the largest gains, with two
additional completions and two additional correct decisions. Both methods
tie on Transfer objects, with 15 completions and 16 correct decisions each.\par
\end{samepage}

\input{figs/3_mechanism_polished_v17}

\begin{samepage}
\subsection{Refresh, conditioning, and adapter targets}
\label{sec:ablation_results}

Table~\ref{tab:core_ablations}(a) crosses two training contexts (current
query or skill start) with three refresh schedules: at every query, at
skill entry and every four queries thereafter, or at skill entry alone.
All schedules use live inputs for action prediction.\par
\end{samepage}

The input ablations each train with one modality removed from the
generator and refresh at every query. The action predictor retains
all inputs. The BEHAVIOR-1K ablations in Table~\ref{tab:core_ablations}
add Cook hot dogs to the four activities in
Table~\ref{tab:five_activity_summary}, giving the five-activity Query
mean of 56.2 Goal Q. On RoboTwin, SR is 62.6\%
with both modules adapted, 60.8\% with only the action model adapted,
and 58.6\% with only the VLM adapted.

%% file: tabs/current_results_structure_v18.tex
\begin{table}[t]
\centering
\small
\setlength{\tabcolsep}{1.8pt}
\renewcommand{\arraystretch}{1.12}
\caption{\textbf{Full-task performance across three VLA backbones.}
Methods for each backbone share a pretrained checkpoint and are evaluated on
50 BEHAVIOR-1K activities. PhaseLoRA and NestedVLA are adapted to this benchmark.
We average SR (\%) and Goal Q (0--100) equally across activities.}
\label{tab:current_results}
\begin{tabularx}{\columnwidth}{@{}>{\raggedright\arraybackslash}X|cc|cc|cc@{}}
\toprule
\tableheadrow
& \multicolumn{2}{c|}{\tablegroup{QwenPI\_v3}} & \multicolumn{2}{c|}{\tablegroup{$\pi_{0.5}$}}
  & \multicolumn{2}{c@{}}{\tablegroup{GR00T N1.7}} \\
\cmidrule(lr){2-3}\cmidrule(lr){4-5}\cmidrule(l){6-7}
\tableheadrow
Method & \textbf{SR} & Q & \textbf{SR} & Q & \textbf{SR} & Q \\
\midrule
No LoRA & 25.5 & 47.5 & 24.8 & 47.2 & 23.4 & 45.6 \\
Shared LoRA\venue{ICLR'22}~\citep{hu2021lora} & 29.8 & 50.2 & 28.6 & 51.0 & 28.9 & 51.1 \\
PhaseLoRA\venue{NeurIPS'26}~\citep{guo2026phaselora} & 31.2 & 53.0 & 30.8 & 53.0 & 29.1 & 51.2 \\
NestedVLA\venue{NeurIPS'26}~\citep{nestedvla2026} & 31.4 & 53.8 & 31.0 & 53.1 & 29.7 & 52.4 \\
\midrule
\tablefocusrow
\textbf{WeaveVLA (ours)} & \tableresult{34.5} & \tableresult{56.8} & \tableresult{33.9} & \tableresult{56.0} & \tableresult{32.4} & \tableresult{55.2} \\
\bottomrule
\end{tabularx}
\end{table}

%% file: tabs/behavior_five_task_summary.tex
\begin{table*}[t]
\centering
\small
\setlength{\tabcolsep}{3pt}
\renewcommand{\arraystretch}{1.06}
\caption{\textbf{Full-task evaluation of adapter variants on four BEHAVIOR-1K activities.}
Each cell summarizes 150 rollouts per activity and variant
(three training seeds, ten starts per seed, five rollouts per start).
SR is full-task success (\%), and Q is Goal Q (0--100).
The last three column groups give Query minus each control, in
percentage points for SR and points for Q.}
\label{tab:five_activity_summary}
\begin{tabularx}{\textwidth}{@{}l|*{6}{>{\raggedleft\arraybackslash}X}*{2}{>{\bfseries\raggedleft\arraybackslash}X}|*{6}{>{\raggedleft\arraybackslash}X}@{}}
\toprule
\tableheadrow
& \multicolumn{2}{c}{\tablegroup{Static}} & \multicolumn{2}{c}{\tablegroup{Constant}}
& \multicolumn{2}{c}{\tablegroup{Entry}} & \multicolumn{2}{c|}{\tablegroup{\textbf{Query}}}
& \multicolumn{2}{c}{\tableresult{vs. Static}} & \multicolumn{2}{c}{\tableresult{vs. Constant}}
& \multicolumn{2}{c}{\tableresult{vs. Entry}} \\
\tableheadrow
Activity & SR & Q & SR & Q & SR & Q & SR & Q & SR & Q & SR & Q & SR & Q \\
\midrule
Turn on radio & 36.0 & 45.0 & 34.0 & 43.2 & 38.0 & 47.2 & 40.7 & 49.0 & +4.7 & +4.0 & +6.7 & +5.8 & +2.7 & +1.8 \\
Pick up trash & 44.0 & 52.0 & 42.0 & 50.4 & 46.0 & 54.4 & 49.3 & 57.8 & +5.3 & +5.8 & +7.3 & +7.4 & +3.3 & +3.4 \\
Move boxes & 56.0 & 62.4 & 54.0 & 61.6 & 58.0 & 64.0 & 60.0 & 65.8 & +4.0 & +3.4 & +6.0 & +4.2 & +2.0 & +1.8 \\
Make popcorn & 36.0 & 46.0 & 34.0 & 44.8 & 38.0 & 47.2 & 44.0 & 52.8 & +8.0 & +6.8 & +10.0 & +8.0 & +6.0 & +5.6 \\
\midrule
\tablefocusrow
Four-activity mean & 43.0 & 51.4 & 41.0 & 50.0 & 45.0 & 53.2 & \tableresult{48.5} & \tableresult{56.4} & \tablegain{+5.5} & \tablegain{+5.0} & \tablegain{+7.5} & \tablegain{+6.4} & \tablegain{+3.5} & \tablegain{+3.2} \\
\bottomrule
\end{tabularx}
\end{table*}

%% file: tabs/main_results.tex
\begin{table}[t]
\centering
\small
\caption{\textbf{Conditioning and initialization of action LoRA on RoboTwin.}
We compare shared and generated adapters across three ranks. SR (\%) averages
ten tasks, with fewer than 50 rollouts per task in some settings.
Training and evaluation seeds are 42 and 0. Each contrast is the mean
$\pm$ sample SD of the ten task-level SR differences, in percentage points.
Dashes mark configurations without runs.}
\label{tab:main_results}
\setlength{\tabcolsep}{1.6pt}
\begin{tabularx}{\columnwidth}{@{}>{\raggedright\arraybackslash}X|rrr@{}}
\toprule
\tableheadrow
Condition & $r=8$ & $r=16$ & $r=64$ \\
\midrule
Frozen base (no LoRA) & \multicolumn{3}{c}{49.9} \\
Shared LoRA & \tableresult{59.6} & 57.2 & 58.0 \\
Fixed condition & 54.0 & 56.9 & 53.7 \\
Current context & 56.6 & \tableresult{60.5} & 59.2 \\
\tablefocusrow
Current, scaled $A$ init. & -- & 60.2 & \tableresult{62.4} \\
\midrule
Current $-$ Shared & $-3.0\pm8.8$ & $+3.3\pm8.0$ & $+1.2\pm8.6$ \\
Current $-$ Fixed & $+2.6\pm7.1$ & $+3.6\pm10.7$ & $+5.5\pm10.5$ \\
Scaled $-$ Shared & -- & $+3.0\pm8.7$ & $+4.4\pm8.0$ \\
\bottomrule
\end{tabularx}
\end{table}

%% file: tabs/real_robot_results.tex
\begin{table}[t]
\centering
\small
\setlength{\tabcolsep}{3pt}
\renewcommand{\arraystretch}{1.08}
\caption{\textbf{Real-robot evaluation on memory-dependent tasks.}
We compare WeaveVLA with shared LoRA (Static) on Mobile ALOHA, using
20 matched-reset trial pairs per task. Task success counts completions,
and decision success counts correct memory-dependent choices. The task
rows give successes out of 20 trials per method. The last row gives
macro rates (\%).}
\label{tab:real_robot_results}
\begin{tabularx}{\columnwidth}{@{}>{\raggedright\arraybackslash}X|cccc@{}}
\toprule
\tableheadrow
& \multicolumn{2}{c}{\tablegroup{Task success}} & \multicolumn{2}{c}{\tablegroup{Decision success}} \\
\cmidrule(lr){2-3}\cmidrule(l){4-5}
\tableheadrow
Task & Static & WeaveVLA & Static & WeaveVLA \\
\midrule
Pour twice & 11 & 12 & 14 & 15 \\
Brush in order & 11 & 12 & 13 & 14 \\
Transfer objects & 15 & 15 & 16 & 16 \\
Shell game & 10 & 12 & 12 & 14 \\
Imitate breakfast & 3 & 4 & 9 & 10 \\
\midrule
\tablefocusrow
Task-macro mean & 50.0 & \tableresult{55.0} & 64.0 & \tableresult{69.0} \\
\bottomrule
\end{tabularx}
\end{table}

%% file: tabs/core_ablations_structure_v18.tex
\begin{table*}[t]
\centering
\footnotesize
\setlength{\tabcolsep}{2.5pt}
\renewcommand{\arraystretch}{1.06}
\caption{\textbf{Ablations of LoRA refresh, generator inputs, and adapter placement.}
BEHAVIOR-1K averages full-task SR (\%) and Goal Q over five activities.
Each training context in (a) uses the same checkpoint across refresh
schedules. All variants in (b) refresh at every query. RoboTwin reports mean
SR over ten tasks and SD across seeds. Parentheses give differences from the shaded
reference, in percentage points for SR and points for Goal Q.}
\label{tab:core_ablations}
\begin{minipage}[t]{0.425\textwidth}
\vspace{0pt}
\setlength{\tabcolsep}{1.7pt}
\begin{tabularx}{\linewidth}{@{}>{\centering\arraybackslash}X|cc|cc@{}}
\toprule
\tableheadrow
\multicolumn{5}{c}{\textbf{(a) BEHAVIOR-1K refresh}} \\
\tableheadrow
 & \multicolumn{2}{c|}{\tablegroup{Current query}}
 & \multicolumn{2}{c}{\tablegroup{Skill start}} \\
\tableheadrow
Refresh schedule & SR & Goal Q & SR & Goal Q \\
\midrule
\tablefocusrow
Every query & \textbf{47.3} & \textbf{56.2} & \textbf{43.7} & \textbf{52.6} \\
Every 4 queries & 46.1 & 55.1 & 43.5 & 52.4 \\
At skill entry & 44.9\,\tabledrop{($-2.4$)} & 53.9\,\tabledrop{($-2.3$)} & 42.9 & 52.1\,\tabledrop{($-0.5$)} \\
\bottomrule
\end{tabularx}
\end{minipage}\hfill
\begin{minipage}[t]{0.295\textwidth}
\vspace{0pt}
\begin{tabularx}{\linewidth}{@{}>{\centering\arraybackslash}X|rr@{}}
\toprule
\tableheadrow
\multicolumn{3}{c}{\textbf{(b) BEHAVIOR-1K inputs}} \\
\tableheadrow
Condition & SR & Goal Q \\
\midrule
\tablefocusrow
\textbf{Full WeaveVLA} & \textbf{47.3} & \textbf{56.2} \\
w/o skill text & 43.3\,\tabledrop{($-4.0$)} & 52.5\,\tabledrop{($-3.7$)} \\
w/o images & 42.5\,\tabledrop{($-4.8$)} & 51.7\,\tabledrop{($-4.5$)} \\
w/o robot state & 44.9\,\tabledrop{($-2.4$)} & 54.5\,\tabledrop{($-1.7$)} \\
\bottomrule
\end{tabularx}
\end{minipage}\hfill
\begin{minipage}[t]{0.266\textwidth}
\vspace{0pt}
\begin{tabularx}{\linewidth}{@{}>{\centering\arraybackslash}X|r@{}}
\toprule
\tableheadrow
\multicolumn{2}{c}{\textbf{(c) RoboTwin adapter targets}} \\
\tableheadrow
Adapter target & SR (\%) \\
\midrule
\tablefocusrow
\textbf{VLM + DiT} & $\mathbf{62.6\pm1.2}$ \\
VLM only & $58.6\pm1.4$\,\tabledrop{($-4.0$)} \\
DiT only & $60.8\pm0.8$\,\tabledrop{($-1.8$)} \\
No LoRA & $54.7\pm1.2$\,\tabledrop{($-7.9$)} \\
\bottomrule
\end{tabularx}
\end{minipage}
\end{table*}

%% file: figs/3_mechanism_polished_v17.tex
\begin{figure}[t]
\centering
\includegraphics[width=\columnwidth]{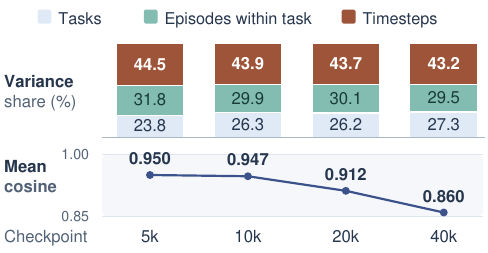}
\caption{\textbf{Variation in generated RoboTwin weight residuals.}
The bars partition $\Delta W$ variance across task, episode, and timestep.
The line shows the mean pairwise cosine similarity between residuals
from different inputs. The checkpoints come from one training seed, with 600 samples per
checkpoint and 144 action-model projections at rank 64.}
\label{fig:mechanism}
\end{figure}

%% file: sec/6_analysis.tex
\section{Analysis}
\label{sec:analysis}

\input{tabs/compute_cost}

\paragraph{Variation during execution.}
In the rank-64 action-only RoboTwin run with scaled $A$ initialization
(Figure~\ref{fig:mechanism}), the variance at 40k is 27.3\% across tasks,
29.5\% across episodes within tasks, and 43.2\% across timesteps within
episodes. Mean pairwise cosine falls from 0.950 at 5k to 0.860 at 40k
(600 inputs per checkpoint, ten tasks).

\Needspace{8\baselineskip}
\paragraph{Context and refresh.}
At a fixed checkpoint, changing the refresh schedule changes when the
policy regenerates the factors. Even between refreshes, the policy takes
current observations and robot state at each query. With current-context
training, refreshing at skill entry, every four queries, and every query
yields Goal Q of 53.9, 55.1, and 56.2, respectively
(Table~\ref{tab:core_ablations}(a)). With skill-entry training, moving
from entry-only to per-query refresh gains 0.5 points. Holding per-query
refresh fixed and comparing training contexts gives a 3.6-point advantage
to current-context training. Removing images from the generator gives
the largest Goal Q drop (4.5 points) among the input ablations.

\paragraph{Full-skill success.}
Figure~\ref{fig:motivation_tests}(c) measures placement completion.
At a fixed checkpoint and refresh schedule, replaying phase-matched
context to the generator raises success by 9.4 percentage points
(95\% CI $[7.6,11.2]$). For the separately trained refresh strategies,
the gain from per-query over skill-entry generation is 5.7 points
(95\% CI $[-1.3,12.7]$).

\Needspace{10\baselineskip}
\paragraph{Capacity controls.}
Query and Constant use the same generator architecture, with live context
and a zero vector as their respective generator inputs. The refresh
comparison also holds the checkpoint fixed within each training context.
Shared LoRA matches the active adapter rank; the state projection, fusion
module, and hypernetworks add trainable parameters. In a separate
three-activity control, rank-80 Shared LoRA has 53.1M trainable parameters
and reaches 49.4\% SR and 57.6 Goal Q. WeaveVLA uses 49.3M and reaches
51.7\% SR and 59.2 Goal Q on the same starts. These runs match training
steps.

\paragraph{Training and inference cost.}
BEHAVIOR-1K costs include all adapter training, including NestedVLA's
skill LoRAs and generator. WeaveVLA trains in 8.2 hours. It uses
125.6 ms/query and 14.4 GiB, 19.1 ms and 1.0 GiB above Shared LoRA
(Table~\ref{tab:compute_cost}). Query latency includes factor generation
and action sampling when they run. Planning and robot execution lie
outside the timed interval.

\input{sec/7_limitations}
\FloatBarrier

%% file: tabs/compute_cost.tex
\begin{table}[t]
\centering
\caption{\textbf{Adapter costs on BEHAVIOR-1K.}
All methods use QwenPI\_v3. Training uses eight A800 GPUs per seed,
and inference uses one RTX 4090 with batch size one.
GPU-hours sum training time across GPUs. Rate is $1000$ divided by
mean latency in milliseconds.}
\label{tab:compute_cost}
\footnotesize
\setlength{\tabcolsep}{3.1pt}
\renewcommand{\arraystretch}{1.12}
\setlength{\aboverulesep}{0.8pt}
\setlength{\belowrulesep}{0.8pt}
\begin{tabularx}{\linewidth}{@{}>{\raggedright\arraybackslash}X|rr|rrr@{}}
\toprule
\tableheadrow
 & \multicolumn{2}{c|}{\tablegroup{Training}}
 & \multicolumn{3}{c@{}}{\tablegroup{Inference}} \\
\tableheadrow
Method
 & \shortstack[r]{Elapsed\\{\scriptsize(h)}}
 & \shortstack[r]{Compute\\{\scriptsize(GPU-h)}}
 & \shortstack[r]{Latency\\{\scriptsize(ms/query)}}
 & \shortstack[r]{Rate\\{\scriptsize(queries/s)}}
 & \shortstack[r]{Peak mem.\\{\scriptsize(GiB)}} \\
\midrule
No LoRA & 0.0 & 0.0 & 98.7 & 10.1 & 13.0 \\
Shared LoRA & 6.5 & 52.0 & 106.5 & 9.4 & 13.4 \\
NestedVLA & 6.9 & 55.2 & 108.6 & 9.2 & 14.4 \\
PhaseLoRA & 7.0 & 56.0 & 114.2 & 8.8 & 13.8 \\
\tablefocusrow
\textbf{WeaveVLA} & 8.2 & 65.3 & 125.6 & 8.0 & 14.4 \\
\bottomrule
\end{tabularx}
\end{table}

%% file: sec/7_limitations.tex
\paragraph{Limitations.}
The placement intervals quantify variation across evaluation starts
for the tested checkpoints. The fixed-checkpoint refresh comparison
in Table~\ref{tab:core_ablations}(a) covers five activities, and
the placement intervention evaluates a single skill.
The capacity control uses a comparable parameter budget rather than
training compute. The physical trials use one platform.

%% file: sec/7_conclusion.tex
\section{Conclusion}
\label{sec:conclusion}
WeaveVLA generates low-rank factors from the planner's active skill
instruction and the current state of execution. It has the highest mean
full-task success across three backbones on 50 BEHAVIOR-1K activities.
The placement tests show phase-specific adapter preferences and higher
skill success with phase-matched context replay. The paired 95\% interval for per-query versus skill-entry generation spans zero.

%% file: sec/9_llm_usage.tex
\section*{LLM Usage Statement}
We used OpenAI ChatGPT and Codex for translation, language editing, and coding assistance.
We used OpenAI image generation to create the three small robot illustrations
labeled Approach, Align, and Insert in Figure~\ref{fig:motivation_hierarchy_v8}(b).